\documentclass[12pt]{article}

\usepackage{sbc-template}
\usepackage{graphicx,url}
\usepackage[utf8]{inputenc}
\usepackage[english]{babel}
\usepackage{graphicx}
\usepackage{booktabs}

\title{Evaluating the Realism, Utility, Diversity and Coherence of Synthetic Inertial Driving Data from CARLA and SUMO}

\author{Renan Florencio\inst{1}, Silvio Fernandes\inst{2}, Paula D. Paro Costa \inst{1} }

\address{ Faculty of Electrical and Computer Engineering -  Unicamp \\
   Campinas -- SP -- Brazil
\nextinstitute
  Computer Science Department - UFERSA \\
   Mossoró -- RN -- Brazil
  \email{r244808@dac.unicamp.br, silvio@ufersa.edu.br, paulad@unicamp.br}
}

\begin{document} 

\maketitle

\begin{abstract}

Collecting inertial data from drivers is often costly, not reproducible, and unsafe. While driving simulators offer a promising alternative for generating synthetic data, the quality of their signals remains insufficiently validated. This study presents a reproducible and flexible pipeline for evaluating synthetic inertial driving data against a naturalistic dataset. As a case study, we generate behavior data using the two widely adopted CARLA and SUMO simulators and compare them with UAH-DriveSet using realism, diversity, coherence, and utility metrics. Results show that the generated data is clearly distinguishable from real data, and fails to improve the model's performances, highlighting simulator limitations and serving as baseline for future improvements.

\end{abstract}

\section{Introduction}
\label{sec:intro}

The Driver Behavior Recognition (DBR) field aims to identify aggressive or abnormal drivers in traffic, supporting accident prevention, personalized alerts, and risk profiling. Although several studies exist in the field, many of them suffer from limited reproducibility due to a reliance on private datasets, while publicly available alternatives remain scarce.

To mitigate the lack of available data, researchers have turned to traffic simulators for synthetic data generation \cite{brahim2022machine, chah2024building, matousek2019Detectinga}. Among these simulators, CARLA \cite{carlasimulator} and SUMO \cite{sumosimulator} are free, open-source, and widely applied in autonomous driving and intelligent transportation systems research. Although they were not originally developed to provide high-quality inertial data, both have been employed in contexts where this data plays a critical role \cite{li2021Novel, stevic2019adas, gutierrez-moreno2022Reinforcement, huelamo2021train}. However, there is still limited evidence that their inertial signals are realistic enough to support driver behavior recognition models in real-world conditions.

To the best of our knowledge, this is among the first studies to systematically generate and evaluate normal and aggressive inertial driving behavior data from both CARLA and SUMO against a naturalistic dataset. More importantly, we make the data generated and code publicly available, enabling reproducible evaluation under different configurations. In short, our contributions are: (1) a pipeline with datasets and code for systematic evaluation and synthetic data generation with CARLA and SUMO\footnote{\url{https://github.com/H-IAAC/simulated_driving_behavior}};
(2) a detailed analysis of inertial data produced by both simulators compared to a naturalistic dataset; and (3) an investigation of how driver behavior parameters influence generated data.

\section{Related Work} \label{sec:relatedwork}



The 2D simulator SUMO (\textit{Simulation of Urban MObility}) was developed in the 2000s to model traffic networks and has since been applied to various mobility researches \cite{sumosimulator}. Years later, the 3D simulator CARLA (\textit{Car Learning to Act}) was introduced as a platform focused on autonomous driving and allowing for the configuration of realistic sensors and environments, supported by the \textit{Unreal Engine\textsuperscript{\textregistered}} physics engine \cite{carlasimulator}. 
In Table~\ref{tab:sims}, we compare the characteristics of both simulators in their current versions, highlighting relevant aspects of driving simulation scenarios.

\begin{table}[htbp]
\centering
\caption{Characteristics of SUMO and CARLA simulators}
\label{tab:sims}
\resizebox{\textwidth}{!}{%
\begin{tabular}{@{}lll@{}}
\toprule
\textbf{Characteristic} & \textbf{SUMO} & \textbf{CARLA} \\ \midrule
Simulation core & 2D with no physics-engine & 3D Physics using Unreal Engine \\
Allows for loaded maps & Yes & Yes \\
Allows for route definition & Yes & Yes \\
Allows adjusting vehicle behavior parameters & Via car-following and lane-changing models & Via agent scripting \\
Simulated noisy data & Not natively & Adjustable Gaussian noise\\
Implements car-following models & Yes, built-in models & Limited via traffic manager basic controls \\
IMU data available & Acceleration and angle & Acceleration, gyroscope and angle \\
Camera and LIDAR data available & No & Yes \\ \bottomrule
\end{tabular}%
}
\end{table}

Table~\ref{tab:sims} shows that although SUMO and CARLA were not specifically designed to simulate data that is typically captured in the real world by Inertial Measurement Units (IMUs) through sensors such as accelerometers and gyroscopes, both simulators provide this information using different strategies. While SUMO lacks a physics engine and simulates sensor readings from programmed trajectories in 2D scenarios, CARLA incorporates an Unreal Engine\textsuperscript{\textregistered}, which can simulate realistic physical interactions in tridimensional environments, including accelerations, rotations, and collisions. Given the inherent challenges of conducting real-world tests and the necessity of large amounts of data, it is expected that researchers will increasingly turn their attentions to CARLA and SUMO to improve the quality of their models.

As noted by Sarker and colleagues, simulators are commonly used to enhance the insights gained from ground-truth data by generating synthetic scenarios that would be impractical or dangerous to capture in real life~\cite{sarker2025comprehensivereviewtrafficdatasets}. This highlights the increasing recognition that synthetic datasets can facilitate controlled, scalable, and repeatable testing, thereby addressing significant gaps left by traditional data collection methods. For example, Chah et al., Han et al. and Russo et al. independently developed simulation-based datasets to tackle the risks, high costs, and limitations associated with capturing rare or hazardous scenarios in real-world environments~\cite{chah2024building,han2024carlaloc,russo2025framework}. Chah et al. used the SUMO simulator to create a diverse database of driving behaviors based on actual urban layouts. Meanwhile, Han et al. developed the CARLA-Loc dataset using the CARLA simulator to assess SLAM algorithms under various challenging conditions. Russo et al. developed a framework for generating synthetic urban mobility datasets with SUMO for anomalous scenarios. 


In some cases, simulators are part of the Software-in-the-Loop (SIL) test strategy, enabling early software validation through tests conducted on a controllable and repeatable virtual environment. For example, ~\cite{zhang2025virtual} builds a digital-twin platform for safety analysis in traffic environments using both SUMO and CARLA, where CARLA provides sensor and perception data while SUMO manages traffic flow, as well as NVIDIA PhysX for accurate physics simulation. The authors verify the platform's ability to reproduce realistic driving scenarios, but do not discuss the quality of the sensor readings obtained from CARLA. ~\cite{czechowski2025deep} presents a review of Deep Reinforcement Learning and Imitation Learning for autonomous driving in the CARLA simulation environment, recognizing that CARLA has become a standard for learning-based autonomous vehicle (AV) research, but highlighting there are still significant limitations to the realism of the simulations. 

Beyond the use of simulated data for validating control algorithms, synthetic datasets are also being used to directly train machine learning models as a means to address privacy and security concerns, but also as a self-supervised strategy to label data that would be hard to annotate in real-world data~\cite{sarker2025comprehensivereviewtrafficdatasets}. For example, Brahim and colleagues train machine learning models, such as XGBoost and LSTMs, with simulated data from CARLA to classify driver behavior, systematically collecting diverse scenarios, including different road types, traffic situations, and weather conditions, while controlling environmental parameters like speed limits and weather~\cite{brahim2022machine}. Similarly, Moreno et al. leveraged CARLA to train their Deep Reinforcement Learning (DRL) agent for autonomous driving~\cite{moreno2022rl}. Their work focused on tackling the complexity of autonomous driving at intersections, which are considered challenging scenarios due to factors like the uncertainty in surrounding vehicle behaviors and the variety of intersection types.

Lastly, previous work showed that sensors generated using those simulators do not accurately mimic real-world sensors, but did not use the generated data to augment naturalistic datasets and test the performance of classifier models \cite{florencio2025fooling}.

These studies demonstrate the versatility of simulation environments and the increasing use of synthetic data to address real-world challenges. However, none have fully validated their capacity of improving the performance of machine learning models. By using data generated from SUMO and CARLA to augment a naturalistic dataset and train models on this data, we aim to assess the realism, diversity, coherence and utility of these simulation tools, providing powerful insights to future simulation-based research.

\section{Method}
\label{sec:pagestyle}

\begin{figure}
    \centering
    \includegraphics[width=1\linewidth]{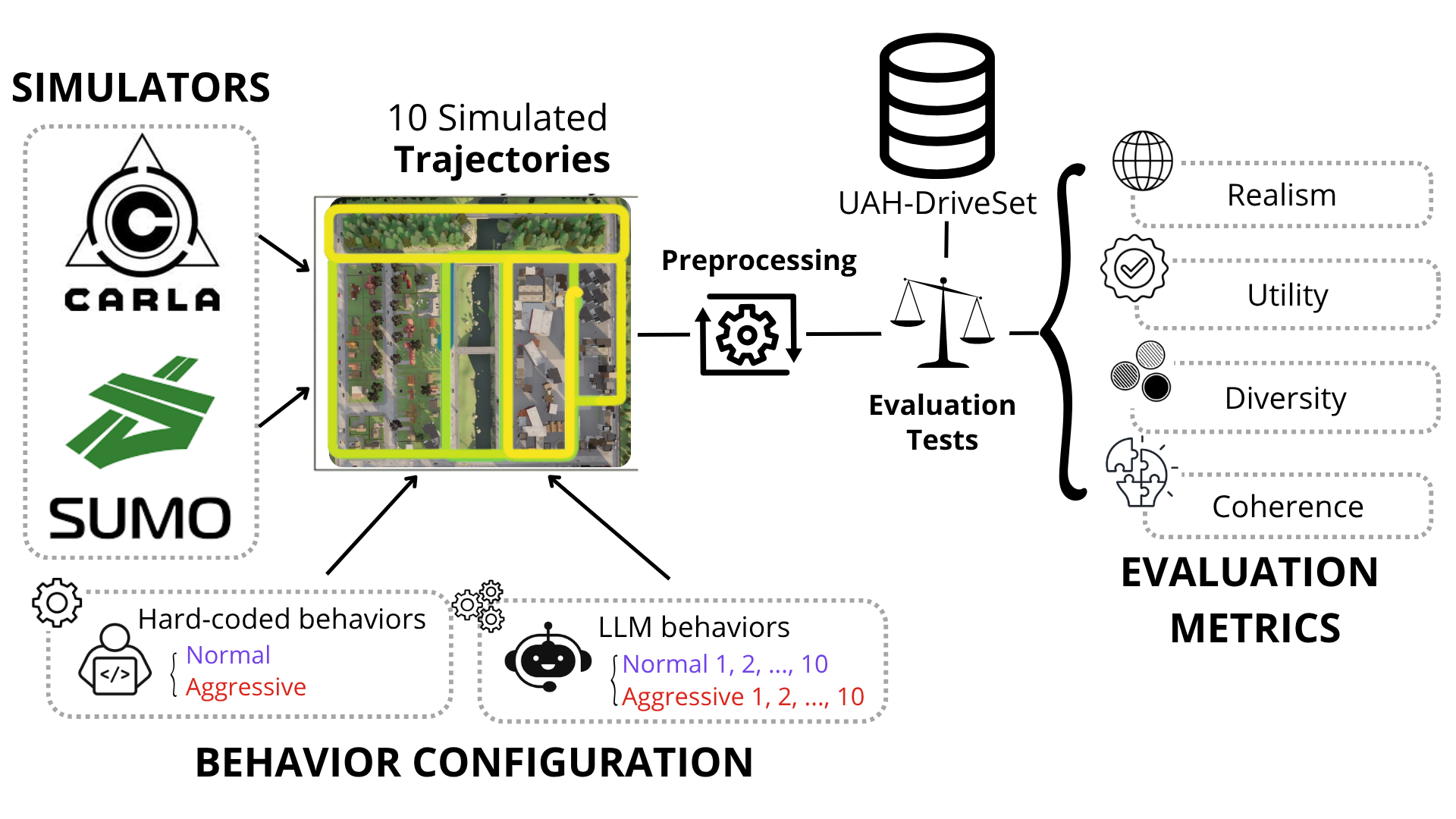}
    \caption{Pipeline for synthetic data generation and evaluation. Both simulators run on 10 different trajectories using hard-coded behavior configurations (the same for all trips) or LLM-generated behavior configurations (one for each trip). The collected data is preprocessed and compared against the naturalistic UAH-DriveSet to evaluate realism, utility, diversity and coherence.}
    \label{fig:diagram}
\end{figure}

As a case study, we generated synthetic data representing normal and aggressive driving behaviors in two traffic simulators and compared them to UAH-DriveSet, a naturalistic dataset \cite{uahdriveset}. Simulator data was generated using a standard map from CARLA and its SUMO counterpart, while maintaining the same routes, as shown in the next subsections and in Figure \ref{fig:diagram}. 

\subsection{Synthetic Data Generation}
\label{sec:geracao}

The data generation process was designed to explore the maximum of each simulator under comparable conditions. The map employed was one of the standard 3D maps from CARLA, \textit{Town01}, which has an official equivalent 2D version for SUMO.  A total of 10 routes covering multiple map points were generated by defining a sequence of waypoints for the vehicles. For both the simulators, normal and aggressive driving profiles were defined by their parameters in two ways: (i) manually fixed applied across all routes, and (ii) Large Language Model (LLM)-generated, allowing variations between routes in an effort to improve diversity. Background vehicles with default parameters were added to both simulators (about 10 present at any given time), and all traffic lights were disabled to reduce simulation complexity. Sensors were collected at 10 Hz, matching the UAH-DriveSet frequency, and CARLA was set to synchronous mode to ensure temporal consistency.

Vehicles were spawned in CARLA using the Traffic Manager (TM) tool, and all 7 parameters unrelated to traffic lights or pedestrians were adjusted. For SUMO, vehicle behavior was modeled using the Extended Intelligent Driver Model (EIDM) for car-following and the SubLane 2015 (SL2015) model for lane-changing, following both the SUMO documentation and recommendations in the literature, totaling 29 parameters \cite{schrader2023comparing}. 
We chose to manually adjust a subset of SUMO parameters that allowed us to align it with CARLA. These parameters control the most important attributes for defining driver behavior, such as distance to leading vehicle, acceleration, braking, and desired speed, respectively for SUMO (Table \ref{tab:params_sumo_fixed}) and CARLA (Table \ref{tab:params_carla_fixed}). 

The LLM, \textit{Gemma 2 9B IT}, was instructed to generate minimum and maximum values for each parameter, conditioned by driver behavior, based on a list of all possible parameters of each simulator, including ranges and default values. Then, the obtained values were used to model a normal distribution that could be sampled for each behavior and route, resulting in 20 sets of parameters. This procedure was designed to emulate the different nuances of drivers in the same behavior category, improving the diversity of each class, since not all aggressive or normal drivers should behave exactly the same. The full parameter configurations and the LLM prompt are available in our GitHub repository.

\begin{figure}
    \centering
    \includegraphics[width=1\linewidth]{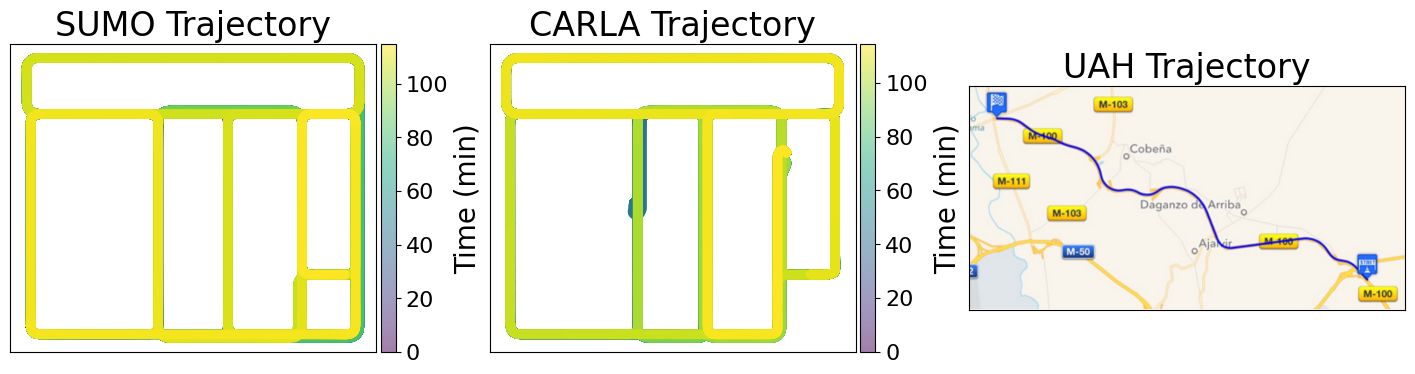}
    \caption{Examples of SUMO, CARLA and UAH-DriveSet trajectories through time. SUMO and CARLA performed similar routes that differ from UAH-DriveSet.}
    \label{fig:trajetorias}
\end{figure}

In total, CARLA produced 194 minutes of data under fixed parameters and 201 minutes under LLM parameters, while SUMO produced 216 and 293 minutes, respectively. Differences in total data duration across simulators are expected due to the different traffic, routing, and vehicle control mechanisms employed, as well as occasional premature terminations in CARLA when vehicles became stuck. Examples of trajectories from SUMO, CARLA, and the UAH-DriveSet are shown in Figure \ref{fig:trajetorias}.


\begin{table}[htb]
\centering
\begin{tabular}{@{}lcc@{}}
\toprule
\textbf{Parameters} & \textbf{Normal} & \textbf{Aggressive} \\ \midrule
Minimum distance to leading vehicle (m) & 2.5 & 1.0 \\
Theoretic maximum velocity (m/s) & 200 & 250 \\
Acceleration capacity (m/s²) & 2.6 & 3.5 \\
Braking capacity (m/s²) & 4.5 & 5.5 \\
Lane speed factor & 1.0 & 1.2 \\
Emergency brake (m/s²) & 9.0 & 10.0 \\ \bottomrule
\end{tabular}
\caption{Example of behavior parameters for normal and aggressive profiles in SUMO.}
\label{tab:params_sumo_fixed}
\end{table}


\begin{table}[htb]
\centering
\begin{tabular}{lcc}
\toprule
\textbf{Parameter} & \textbf{Normal} & \textbf{Aggressive} \\ \midrule
Minimum distance to leading vehicle (m) & 3 & 1 \\
Chance of ignoring stop signs (\%) & 0 & 20 \\
Chance of ignoring vehicles (\%) & 0 & 10 \\
Chance of staying on slow lane (\%) & 30 & 0 \\
Chance of left lane-change (\%) & 5 & 20 \\
Chance of right lane-change (\%) & 5 & 20 \\
Difference of target speed vs. limit (\%) & 20 & -15 \\ \bottomrule
\end{tabular}%
\caption{Example of behavior parameters for normal and aggressive profiles in CARLA.}
\label{tab:params_carla_fixed}
\end{table}


\subsection{UAH-DrivesSet} 
\label{sec:uah}


The UAH-DriveSet dataset was collected using the DriveSafe smartphone application and includes recordings from six drivers across six vehicles. Driving sessions covered two road types (motorways and secondary roads) and three behavioral states (normal, aggressive, and drowsy), totaling over 500 minutes of sensor data \cite{uahdriveset}. It was selected as the baseline for this study because it remains the only public dataset with annotated driving behaviors and is among the most frequently cited in the DBR domain \cite{sarker2025comprehensivereviewtrafficdatasets}. The study specifically relies on accelerometer, gyroscope, and GPS data, where inertial measurements are sampled at 10 Hz on three axes, and GPS data, providing position, speed, and angle, is sampled at 1 Hz.

This work considers only normal and aggressive behaviors, excluding drowsy driving due to the challenges of simulating such conditions inside the simulators. Data from five drivers were consolidated into a single dataset and partitioned into training and validation sets. To align the
low-frequency GPS signals, nearest-neighbor upsampling was applied. The final dataset comprises approximately 250 minutes of training data and 60 minutes of validation data.

\subsection{Metrics of Synthetic Data Quality} 
\label{sec:métricas}

We performed a comprehensive evaluation of the synthetic data, considering realism, diversity, coherence, and utility based on the literature \cite{alzahrani2024experience}. A more detailed explanation of the methods for measuring each metric, TRTS (Train on Real, Test on Synthetic), DS (Discriminative Score), PS (Predictive Score) and t-SNE, is shown in \ref{sec:modelos} below.

    
    


\begin{itemize}
    \item \textit{Realism}: Measures the extent to which synthetic data points replicate real-world data, including tendencies and statistical properties. Three methods are used to evaluate it: TRTS, DS and t-SNE 2D.
    \item \textit{Diversity}: Measures the variety and coverage of the synthetic data, evaluating its ability to represent the  diversity in the real data, such as aggressive behavior across a wide range of drivers. Diversity is measure through 2D t-SNE projections.
    \item \textit{Coherence}: Measures the internal consistency and logical structure of the data as a whole, ensuring that normal and aggressive drivers consistently remain distinguishable and different distributions. PS will be used to evaluate coherence.
    \item \textit{Utility}: One of the most commonly used metrics for assessing synthetic data, measuring its practical value in achieving its goal, such as improving the performance of classification models. It will be evaluated through PS and TRTS.
\end{itemize}

\subsection{Testing Synthetic Data Quality} 
\label{sec:modelos}

For each of the four evaluation topics, we used at least one metric. Hyperparameter sweeps were performed for Random Forest, SVC, and XGBoost classifiers. For the best model, eight runs were performed. Since there was no variation in results for any of them, the standard deviation is omitted from the results. Data generated by the simulators is considered synthetic, and data from the UAH-DriveSet is considered real. The following are the four approaches used in the evaluation.

\begin{itemize}
    \item \textit{Train on Real, Test on Synthetic (TRTS)}: Real data is used for training, and synthetic data is used for validation. Good performance indicates realism and utility of the data.

    \item \textit{Discriminative Score (DS)}: Real and synthetic data are combined, labeled accordingly, and split into training and validation for classification. Good performance indicates that real and synthetic data are easily distinguishable, meaning the synthetic data is not realistic.
    
    \item \textit{Predictive Score (PS)}: Real data is augmented with synthetic data for training, and validation is performed only on real data. Augmentations of 20\%, 60\%, and 100\% (or maximum available) synthetic data were tested. Improvements over models trained solely on real data would indicate coherence and realism of the synthetic data.

    \item \textit{t-SNE visualization}: High-dimensional data is projected into a 2D space, making it a qualitative evaluation metric for realism and diversity. Large overlaps between real and synthetic data indicate realism and diversity. The frequency-domain characteristics of the time series were also evaluated through the Fourier Transform.

\end{itemize}

The models were trained using only sensors common to each simulator and the UAH-DriveSet. For SUMO, these included acceleration magnitude, velocity, and angle, while for CARLA, they comprised three-axis accelerometer and gyroscope data, acceleration magnitude, and angle. When training and validating exclusively on UAH-DriveSet, the inputs were three-axis accelerometer and gyroscope signals, velocity, and angle. To ensure fair comparison, sensors absent from CARLA or SUMO were excluded, and absolute positions were discarded due to simulator-specific coordinate systems. All experiments using CARLA or SUMO data employ the set of sensors described above, including data augmentation. 

Following standard practice, time series were scaled and segmented into 10-second windows with 5-second overlap prior to classification \cite{bouhsissin2023systematic}. Each one of them was labeled according to the behavior of the driver that generated it, allowing for the application of supervised training methods.

\section{Results}
\label{sec:resultados}

Beyond the comparative analysis with UAH-DriveSet, we provide a GitHub repository ensuring full reproducibility with alternative maps, parameters, and datasets. It includes generated data, simulation settings, and model hyperparameters, serving as a flexible pipeline and baseline for future research on simulator fidelity, sensor post-processing, and benchmarking synthetic data.


Table \ref{tab:trts} reports the results of the TRTS evaluation.
None of the models was capable of achieving good performance, suggesting the synthetic data exhibits low realism and utility. The best result, a $54\%$ F1-score, indicates the simulators failed to generate patterns resembling real-world data and presented poor transferability. LLM-generated parameters show a slight performance increase, indicating that variability may influence the results.


Table \ref{tab:ds} presents the Discriminative Score results. The Random Forest model consistently distinguishes synthetic and real data with a perfect F1-score, regardless of the parameters, further indicating poor synthetic data realism.    


Table \ref{tab:ps} presents the Predictive Score results, ordered by F1-score. The highest performance, $79\%$ F1-score was obtained when training solely on the UAH-DriveSet, without synthetic data augmentation. In comparison, augmented datasets with SUMO and CARLA consistently underperformed, with SUMO presenting a smaller decrease in performance than CARLA. Models trained solely on synthetic data achieved the worst results. Although the augmentation clearly failed with both simulators, data from SUMO caused a smaller loss in performance, and probably holds more potential for improvement through parameter tuning and post-processing, as suggested by prior work \cite{kusari2022enhancing}. No significant differences were observed between fixed and LLM-generated parameters.

Upon further inspection of the generated data and the simulations, one of the hypothesis as to why SUMO causes a smaller degradation in performance compared to CARLA is that its vehicle control mechanisms have better performance. While CARLA simulator was built on a solid physics simulation engine, the vehicle control patterns show a lot of high accelerations and decelerations, leading to readings with large variations and very different from what is expected from a real driver, especially in trailing scenarios. Furthermore, SUMO implements several complex car-following and lane-changing models and provides fine-grained control of its parameters, resulting in a better overall vehicle behavior throughout the simulations, and ultimately generating better sensor readings.     

\begin{figure}[!ht]
    \centering
    \includegraphics[width=0.7\linewidth]{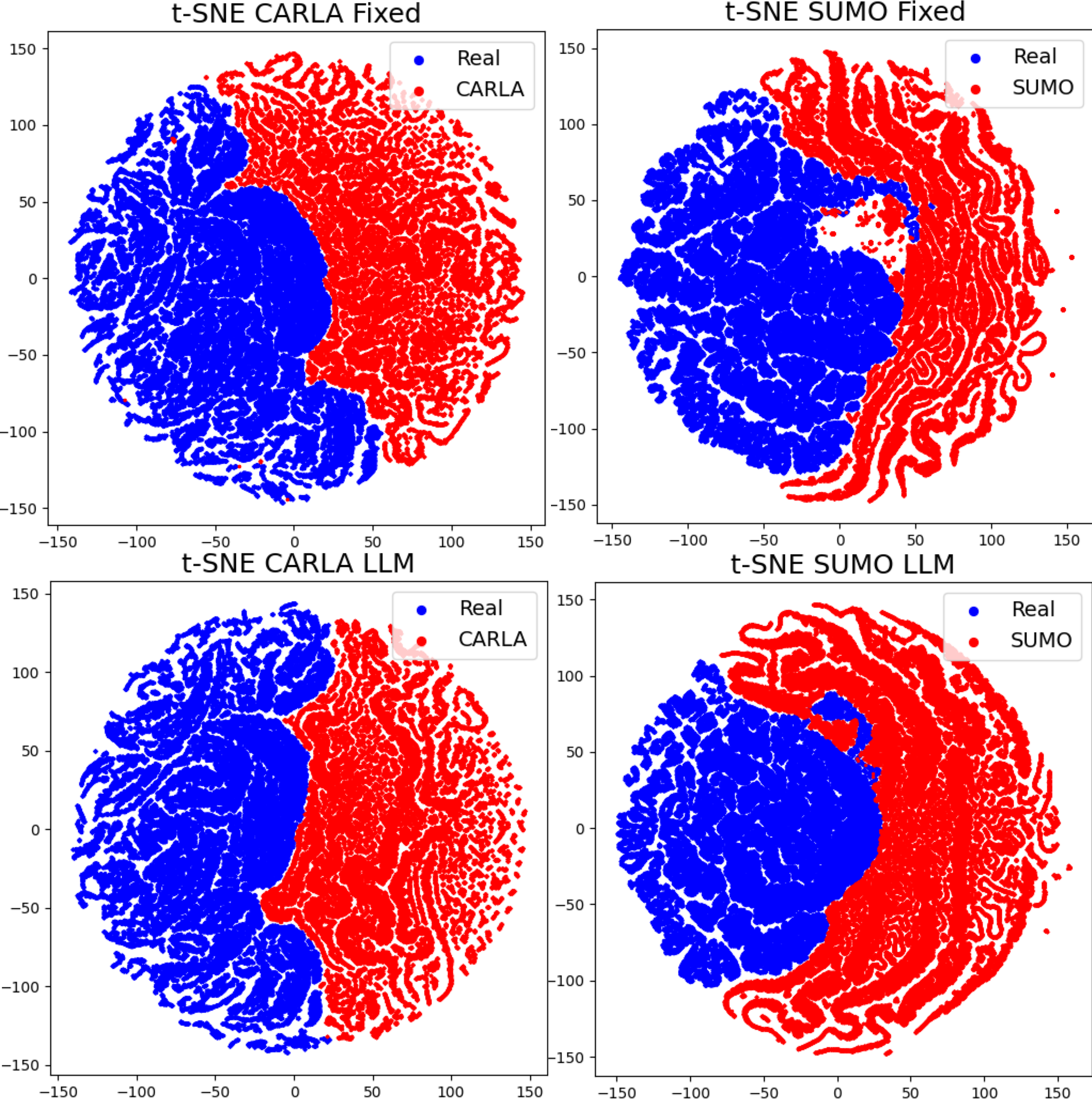}
    \caption{t-SNE projections show a clear separation between real and synthetic data from SUMO and CARLA in the time and frequency domains for fixed and LLM-generated parameters.}
    \label{fig:t-SNE}
\end{figure}

Lastly, the t-SNE 2D projections are shown in Figure \ref{fig:t-SNE}, labeled as real or synthetic for both simulators. Despite the cluster's proximity, the separation between real and synthetic data is evident. For SUMO, almost no intersections are visible, and for CARLA, none are present, reinforcing a lack of diversity and realism. 

In contrast to what was expected, LLM-generated parameters did not seem to enhance diversity. This may indicate a mismatch between simulation parameters and actual simulated vehicle behavior in the simulators. In this case, the variation of the parameters would not have tangible effects during the simulation, and the diversity would not be achieved. This could also be caused by a difficulty of the LLM to generate plausible ranges of values for specific parameters that are hard to estimate without empirical tests, such as the maximum acceleration and lane-changing probabilities. Lastly, the simulation map might have inhibited the manifestation of the desired behaviors. Pinpointing the exact cause of this problem would require extensive experiments on several maps, parameters and LLM prompts. 


\begin{table}[htbp]
\centering

\begin{tabular}{l|cccc}
\textbf{Validation Data} & \textbf{F1-score} & \textbf{Accuracy} & \textbf{Recall} & \textbf{Precision} \\ \midrule
sumo\_llm & 0.54 & 0.55 & 0.55 & 0.54 \\
sumo\_fixed & 0.50 & 0.51 & 0.51 & 0.50 \\
carla\_llm & 0.50 & 0.50 & 0.50 & 0.50 \\
carla\_fixed & 0.43 & 0.59 & 0.59 & 0.34 \\ \bottomrule
\end{tabular}%
\caption{TRTS performance ordered by F1-score. Suffixes \textit{fixed} and \textit{llm} indicate the source of parameters. No model trained on real data performed well on synthetic data. XGB was the best model for all the datasets.}
\label{tab:trts}
\end{table}

\begin{table}[htbp]
\centering
\begin{tabular}{@{}l|cccc@{}}
\textbf{Compared} & \textbf{F1-score} & \textbf{Accuracy} & \textbf{Recall} & \textbf{Precision} \\ \midrule
sumo\_fixed & 1.00 & 1.00 & 1.00 & 1.00 \\
sumo\_llm & 1.00 & 1.00 & 1.00 & 1.00 \\
carla\_fixed & 1.00 & 1.00 & 1.00 & 1.00 \\
carla\_llm & 1.00 & 1.00 & 1.00 & 1.00 \\ \bottomrule
\end{tabular}%
\caption{DS performance ordered by F1-score. Random Forest achieved a perfect F1-score for every dataset, indicating strongly distinguishable synthetic data.}
\label{tab:ds}
\end{table}

\begin{table}[ht]
\centering
\begin{tabular}{l|cccc}
\textbf{Training Dataset} & \textbf{F1-score} & \textbf{Accuracy} & \textbf{Recall} & \textbf{Precision} \\ \midrule
$\diamond$ uah & 0.79 & 0.79 & 0.79 & 0.79 \\
$\dagger$ sumo\_uah\_fixed\_20  & 0.74 & 0.74 & 0.74 & 0.74 \\
$\dagger$ sumo\_uah\_llm\_60  & 0.73 & 0.73 & 0.73 & 0.73 \\
$\dagger$ sumo\_uah\_fixed\_100  & 0.73 & 0.73 & 0.73 & 0.73 \\
$\star$ sumo\_uah\_llm\_20  & 0.73 & 0.73 & 0.73 & 0.73 \\
$\star$ sumo\_uah\_llm\_100 & 0.73 & 0.73 & 0.73 & 0.73 \\
$\star$ sumo\_uah\_fixed\_60 & 0.73 & 0.73 & 0.73 & 0.73 \\
$\dagger$ carla\_uah\_fixed\_20 & 0.66 & 0.67 & 0.67 & 0.68 \\
$\dagger$ carla\_uah\_llm\_20 & 0.66 & 0.67 & 0.67 & 0.69 \\
$\dagger$ carla\_uah\_llm\_60 & 0.65 & 0.66 & 0.66 & 0.69 \\
$\star$ carla\_uah\_fixed\_100 & 0.64 & 0.64 & 0.64 & 0.64 \\
$\star$ carla\_uah\_llm\_100 & 0.63 & 0.63 & 0.63 & 0.63 \\
$\star$ carla\_uah\_fixed\_60 & 0.61 & 0.61 & 0.61 & 0.61 \\
$\star$ carla\_llm & 0.44 & 0.48 & 0.48 & 0.46 \\
$\dagger$ sumo\_llm & 0.42 & 0.49 & 0.49 & 0.48 \\
$\star$ carla\_fixed & 0.38 & 0.49 & 0.49 & 0.48 \\
$\star$ sumo\_fixed & 0.34 & 0.50 & 0.50 & 0.75 \\ \bottomrule
\end{tabular}%

\caption{PS performance ordered by F1-score. Suffixes indicate the source of the data and parameters, with \textit{fixed} and \textit{llm} for synthetic, \textit{uah} for real (dataset), and \textit{20, 60, 100} for synthetic data percentage. The best performance was achieved without any augmentation. \\ Best model: $\star$ RF; $\dagger$ XGB; $\diamond$ SVC.}
\label{tab:ps}
\end{table}

\section{Limitations}

Although the results show strong evidence against the quality of the simulated data, there are limitations to the scope of this study:

\begin{itemize}
    \item \textbf{UAH-DriveSet}: The naturalistic dataset used for comparison is not as diverse as desired, only containing data from six drivers. Instead of selecting normal and aggressive drivers, the six drivers were asked to emulate normal and aggressive behaviors, which might generate unnatural and exaggerated behaviors.
    \item \textbf{Trajectory}: Once the goal was to give both the simulators the same conditions, it was not possible to run them on the same routes as the original dataset, which may have affected the results. On the other hand, synthetic data is often collected for scenarios not present in the original data.
    \item \textbf{Simulated sensors}: The sensors collected from the simulations do not include noise, vibrations and smartphone positioning in their readings, which may make them easier to tell apart from real-world sensors. Postprocessing the data from the synthetic sensors to add noise and vibration effects could make them more realistic, but this process would be specific to each simulator.
    \item \textbf{LLM-generated parameters}: The LLM-generated parameters explored did not improve the results and did not contribute to the desired metrics. A calibration of the parameters using real-word data could yield more relevant results.
\end{itemize}

\section{Conclusion}
\label{sec:conclusao}

This paper introduced a pipeline for synthetic inertial data quality evaluation and a case study of inertial signals generated by the SUMO and CARLA simulators, both widely used in research related to urban mobility. We implemented synthetic datasets for driver behavior using simulator parameters, both manually fixed and LLM-generated. The synthetic data was evaluated considering realism, diversity, coherence, and utility using the naturalistic UAH-Driveset dataset and three different classifiers.
Experimental results indicate that neither SUMO nor CARLA generated inertial signals with sufficient realism or utility to improve driver behavior classification on UAH-DriveSet. Possible causes for this failure include limitations in vehicle control logic, low fidelity of captured sensors, and mismatches between real-world and simulated scenarios.  


Despite CARLA’s 3D environment and physics engine, its sensor outputs remained unrealistic, limiting transferability. In contrast, SUMO’s advanced control models produced more plausible readings but are confined to a 2D space. The divergence between real and simulated routes was treated as an implicit test of transferability, reflecting the typical use case of simulators to model scenarios not easily reproducible in real-world settings.

The findings highlight the need for real-world validation of models trained on virtual environments such as SUMO and CARLA, since relying solely on synthetic data can introduce significant bias in vehicle inertial patterns. Nonetheless, the developed repository, owing to its methodological flexibility, serves as both a framework and a baseline for future research on simulator fidelity, sensor post-processing, and benchmarking synthetic data. It proved effective in systematically evaluating the aspects covered, enabling future studies to concentrate on advancing data synthesis techniques.

Future extensions of this work involve testing post-processed datasets to assess their improvements \cite{han2024carlaloc, chah2024building}, defining parameters in a more rigorous way \cite{kusari2022enhancing}, applying feature extraction techniques prior to training, and incorporating generative models for comparative evaluation.


\section{Acknowledgements}
\noindent
\textit{This project was supported by the Ministry of Science, Technology and Innovations, with resources from Law No. 8.248, of October 23, 1991, under the PPI-SOFTEZ program, coordinated by Softex and published as Cognitive Architectures (Phase 3), Official Gazette  01245.003479/2024-10.}


\bibliographystyle{sbc}
\bibliography{references}

\end{document}